\documentclass[10pt]{article}
\usepackage{amsmath,amssymb,amsthm}
\usepackage[colorlinks=true,allcolors=blue]{hyperref}
\usepackage[dblblindworkshop, final]{neurips_2026}
\workshoptitle{AISciK}

\theoremstyle{definition}
\newtheorem{definition}{Definition}
\newtheorem{example}[definition]{Example}
\newtheorem{remark}[definition]{Remark}

\theoremstyle{plain}
\newtheorem{proposition}[definition]{Proposition}
\newtheorem{lemma}[definition]{Lemma}
\newtheorem{corollary}[definition]{Corollary}
\newtheorem{theorem}[definition]{Theorem}

\newcommand{\W}{W}
\newcommand{\Ev}{\mathsf{E}}
\newcommand{\Iw}{\mathcal{B}}
\newcommand{\Top}{\mathcal{T}}
\newcommand{\Qu}{\mathcal{Q}}
\newcommand{\C}{\mathcal{C}}
\newcommand{\ran}{\operatorname{ran}}
\newcommand{\intr}{\operatorname{int}}
\newcommand{\cl}[1]{\operatorname{cl}(#1)}
\newcommand{\up}{\mathord{\uparrow}}
\newcommand{\den}[1]{[#1]}

\title{Generation in the Limit as a Criterion of Scientific Success}
\author{Brett Mullins \\ Allegheny College \\ \texttt{bmullins@allegheny.edu}}
\date{}

\begin{document}
\maketitle

\begin{abstract}
    \noindent Generative models are judged to be learning, rather than reproducing their training data, when their outputs are valid and novel; Kleinberg and Mullainathan's generation in the limit idealizes this standard for the task of learning a formal language. We ask what it amounts to as a criterion of success for generative AI in science. In the topological framework of formal learning theory, generation is dual to the well-studied criterion of identification in the limit: identification seeks conjectures at least as strong as the true answer, generation seeks verifiable predictions at least as weak. Novelty in generation admits two readings: a prediction may be merely unobserved, or not entailed by the evidence. Only the second, logical novelty, commits a generator to predictions the evidence does not guarantee, and unlike the first it is insensitive to how evidence is labeled. Logical generation and identification are independent in general; however, on binary (yes/no) questions the former implies the latter.
\end{abstract}

\section{Introduction}

Generative models are usually judged to be learning, rather than reproducing their training data, when their outputs are valid and novel, with novelty measured against the training data: an output not present in the corpus counts as new. Seeking to explain the empirical success of large language models, Kleinberg and Mullainathan \cite{km24} gave this standard an idealized form in the context of learning a formal language. In their model, an adversary enumerates the strings of an unknown language drawn from a countable collection, and a generator succeeds --- \emph{generates in the limit} --- if it eventually outputs only strings that belong to the target language and have not yet been presented. Their result is that this is achievable for every countable collection, including those for which identifying the language is impossible \cite{gold67,angluin80}. A substantial literature has followed \cite{rt24,cp25,kmv25,kw25}, concerned largely with how much of a target language a generator can cover and with how generation relates to identifying the target language.

We ask what generation in the limit amounts to as a criterion of scientific success, and we do so by recasting it within the topological framework of formal learning theory \cite{kelly96,gk17}. In this setting, empirical questions are countable partitions of a set of possible worlds into answers --- candidate physical laws or governing mechanisms, for instance --- while evidence tokens represent experimental outcomes or observable structures. A well-studied success criterion with an exact topological characterization is \emph{identification in the limit}: a learner converges to the true answer as evidence accumulates. Our first observation is that generation is dual to identification: the one asks for conjectures at least as strong as the true answer, the other for predictions at least as weak. Despite this duality, the two criteria are independent in general, so that a question may admit one sort of learner but not the other.

Our second observation is that novelty admits two readings that Kleinberg and Mullainathan's definition does not distinguish, though their setting can express both. A prediction may be merely unobserved, or it may not be entailed by what has been observed, which we call \emph{empirical novelty} and \emph{logical novelty} respectively. In AI-driven scientific discovery, such as materials generation or protein design, this separates a model generating a structure merely absent from the training set from a model generating a structure that goes beyond what the data already entail. An AI system can produce endless unobserved output while asserting nothing its evidence does not already imply; only the stronger reading involves it in a commitment that could turn out to be wrong. The two also differ as formal criteria: unlike empirical novelty, logical novelty is insensitive to how the evidence is labeled and is available only for questions on which the evidence never conclusively verifies the true answer. Kleinberg and Mullainathan's own guarantee for finite collections of languages illustrates the gap: their generator outputs only strings entailed by the sample, so it is empirically novel yet, in the limit, never logically novel. Logical novelty also sharpens the relation to identification. On binary (yes/no) questions, logical generability implies identifiability. On topologically rich spaces of worlds, binary questions whose answers are never conclusively verified are not identifiable. Therefore, no binary question in such a case admits logically novel generation.

We make the following contributions:
\begin{enumerate}
    \itemsep0em
    \item We formulate generation in the limit for empirical questions rather than formal languages, with predictions as verifiable propositions, which contains the setting of \cite{km24} as a special case (Sections~\ref{sec:model}--\ref{sec:crit} and Appendix~\ref{app:km}).
    \item We separate empirical from logical novelty, showing that only the second commits a generator to predictions the evidence does not guarantee (Section~\ref{sec:crit}).
    \item We give topological necessary conditions for logical generation and characterize it exactly on binary questions (Section~\ref{sec:top}).
    \item We show that logical generation and identification are independent in general and that on binary questions the first is strictly stronger, and, combined with a Baire-category fact about identification, that on Baire spaces no binary question is logically generable (Section~\ref{sec:top}).
\end{enumerate}

\section{Worlds, Evidence, and Generators}
\label{sec:model}

Let $\W$ be a non-empty set of possible worlds and $\Ev$ a countable set of possible evidence, with $\den{\cdot} : \Ev \to 2^{\W}$ assigning to each token $a$ the proposition $\den{a}$ that $a$ obtains, that is, the set of worlds in which $a$ is observable. For $w \in \W$, let $\Ev_w = \{a \in \Ev : w \in \den{a}\}$ be assumed non-empty so that every world can possibly be observed. A \emph{history} is a finite sequence $\sigma = (a_1, \dots, a_t)$ from $\Ev$, with \emph{information state} $\den{\sigma} = \bigcap_{i \leq t} \den{a_i}$ and $\den{()} = \W$; $\sigma$ is a \emph{history for $w$} if $w \in \den{\sigma}$ or, equivalently, if every $a_i \in \Ev_w$. Possible information states include $\W$ and are closed under finite intersection ($\den{\sigma} \cap \den{\tau} = \den{\sigma\tau}$), so they form a countable basis $\Iw$ (countable since $\Ev$ is) for a topology $\Top$ on $\W$. The open sets of $\Top$ are exactly the propositions verifiable with certainty with respect to $\Ev$ (Appendix~\ref{app:kelly}).

An \emph{environment} for $w$ is an infinite sequence $\varepsilon$ from $\Ev_w$ such that for every $a \in \Ev_w$ there is $t \in \mathbb{N}$ with $\den{\varepsilon | t} \subseteq \den{a}$, where $\varepsilon | t$ denotes the prefix of $\varepsilon$ of length $t$. This condition models a \emph{diligent inquirer}: one who eventually receives information at least as strong as any evidence available.\footnote{Diligence then extends from tokens to every verifiable proposition: for any open $U$ containing $w$, eventually $\den{\varepsilon|t} \subseteq U$ (Lemma~\ref{lem:dil}).} This is the notion of a sound and complete data stream in \cite{bgs15}: it does not require every true token eventually to appear, only to be entailed, so what matters is what the evidence establishes, not which tokens carry it. An \emph{empirical question} is a countable partition $\Qu$ of $\W$ into \emph{answers}, with $Q_w$ the answer true in $w$.

A \emph{learner} $L$ maps histories to propositions $L(\sigma) \subseteq W$. A \emph{generator} $G$ maps histories to \emph{predictions}, which are verifiable propositions: $G(\sigma) \subseteq \W$ is open in $\Top$. A prediction may thus be disjunctive (``one of these outcomes will be observed''), which is often how scientific predictions are made. A \emph{token generator} is the special case that names a single piece of evidence: there is a map $g$ from histories to $\Ev$ with $G(\sigma) = \den{g(\sigma)}$. The generators of \cite{km24}, which output a single string, are token generators. Note that we impose no computability constraints on either learners or generators.

\section{Two Criteria, and Two Notions of Novelty}
\label{sec:crit}

\begin{definition}[Identification in the limit \cite{kelly96}]
    \label{def:id}
    $L$ identifies at $w$ iff for every environment $\varepsilon$ for $w$ there is $t^{*}$ with $w \in L(\varepsilon|t) \subseteq Q_w$ for all $t \geq t^{*}$. $L$ identifies in the limit iff it identifies at every $w \in \W$.
\end{definition}

We say $\Qu$ is \emph{identifiable} if some learner identifies it in the limit. Identifying a question is weaker than conclusively verifying its answers. The evidence \emph{conclusively verifies} an answer when it entails it at some finite stage, and the inquirer then knows the answer; an identifier may instead converge without ever being in a position to know that it has. For the question $\{\{x\}, \W \setminus \{x\}\}$ on the Cantor space $2^\omega$, for instance, the truth at $x$ is identified but never conclusively verified (Section~\ref{sec:top}).

A learner and a generator differ in what they put forward with respect to an empirical question. A learner conjectures a proposition and is evaluated on whether it entails the true answer while remaining true at $w$; without loss of generality it may simply output answers. A generator puts forward a prediction about what will be observed, which is why predictions are required to be verifiable. A generator need never say which answer it takes to be true, though, as we show below, every logically novel prediction implicitly rules some answer out. The two generative criteria below share that reading and differ only in what makes a prediction worth making, since it is easy to predict what has already happened, or what the evidence has already guaranteed.

\begin{definition}[Generation in the limit]
    \label{def:gen}
    Let $G$ be a generator, $w$ a world, and $\sigma$ a history. The prediction $G(\sigma)$ is \emph{valid} at $w$ if
    \[
        Q_w \subseteq G(\sigma),
    \]
    \emph{logically novel} at $\sigma$ if
    \[
        \den{\sigma} \not\subseteq G(\sigma),
    \]
    and, when $G = \den{g(\cdot)}$ is a token generator, \emph{empirically novel} at $\sigma$ if
    \[
        g(\sigma) \notin \sigma.
    \]
    $G$ \emph{$\ell$-generates} at $w$ iff for every environment $\varepsilon$ for $w$ there is $t^{*} \in \mathbb{N}$ such that for all $t \geq t^{*}$, $G(\varepsilon|t)$ is valid at $w$ and logically novel at $\varepsilon|t$. A token generator \emph{$e$-generates} at $w$ iff the same holds with empirical novelty in place of logical novelty. $G$ $\ell$-generates (resp.\ $e$-generates) in the limit iff it does so at every $w \in \W$.
\end{definition}

Validity says that the prediction is entailed by the true answer: it holds in every world sharing $w$'s answer.\footnote{Appendix~\ref{app:cond} discusses a weaker, conditional form of validity.} The valid predictions for an answer are thus the verifiable propositions containing it; answers partition $\W$, but their sets of valid predictions overlap and nest, as rival theories share consequences. Logical novelty says the prediction does not follow from what has been observed. Empirical novelty says the predicted evidence has not yet been observed. It is a property of the token $g(\sigma)$, not of the proposition $G(\sigma)$: two tokens with the same content predict the same thing but may differ in empirical novelty, a fact Section~\ref{sec:top} exploits.

The two novelty conditions apply to different kinds of prediction, and this asymmetry is itself instructive. Empirical novelty is a property of a data item: it asks whether a particular output appears in the record. It has no sensible analogue for propositional predictions, since the tautology $\W$ is always valid and is never the content of an observed token unless some token is uninformative, true in every world. Logical novelty is a property of a proposition and makes sense for any verifiable prediction. For token generators, the two are comparable: an observed token is entailed by the history containing it, so logical novelty implies empirical novelty, and every token $\ell$-generator is an $e$-generator. The converse fails, as the example at the end of this section shows. Since token predictions are a special case of verifiable predictions, every impossibility result for $\ell$-generation below applies to token generators \emph{a fortiori}.

\paragraph{Duality with identification.} Identification requires $L(\sigma) \subseteq Q_w$; generation requires $Q_w \subseteq G(\sigma)$. Conjectures are at least as \emph{strong} as the true answer, against predictions at least as \emph{weak}: identification locates the truth from inside, with any proposition, and generation from outside, with verifiable ones. When both succeed, $L(\sigma) \subseteq Q_w \subseteq G(\sigma)$, so a correct conjecture entails every valid prediction; predictions are consequences of what an identifier conjectures. A valid prediction is also automatically true at the actual world, since $w \in Q_w \subseteq G(\sigma)$, whereas identification must require $w \in L(\sigma)$ separately.

The two activities also differ in their limiting behavior. An identifier converges: its conjectures eventually stabilize inside the true answer. An $\ell$-generator provably cannot. Every valid prediction is an open set containing $w$, so by diligence it is eventually entailed by the evidence (Lemma~\ref{lem:dil}) and is never logically novel again. Each prediction is therefore used at only finitely many stages, and the generator must keep producing new ones forever. Generation succeeds by being eventually always right, not by settling on anything. Section~\ref{sec:top} shows the two success criteria are independent in general, and where they meet.

\paragraph{Logical novelty is commitment.} Let an answer be \emph{live} at $\sigma$ if it is consistent with the evidence, i.e., meets $\den{\sigma}$. A prediction that is merely unobserved but entailed holds at every world consistent with the evidence, whichever live answer is true. It does not commit a generator to an answer. A logically novel prediction fails at some such world, and that world lies in some live answer. The following proposition makes this precise.

\begin{proposition}[No hedging]
    \label{prop:risk}
    If $G(\sigma)$ is valid for every live answer at $\sigma$, then $\den{\sigma} \subseteq G(\sigma)$.
\end{proposition}

Equivalently, a logically novel prediction is invalid for some live answer. A generator cannot hedge across the live answers. Every logically novel prediction is an implicit bet against some hypothesis that the evidence has not ruled out.

\paragraph{Example: Kleinberg and Mullainathan's guarantee.} The language-learning setting of \cite{km24} is the special case in which each world is an enumeration of a language from a countable collection $\C$, the evidence tokens are strings, a string is observable at a world iff it belongs to the enumerated language, and the question asks which language is being enumerated (Appendix~\ref{app:km}). Let $S$ be the set of strings in a history $\sigma$. A string $a$ is then a valid prediction exactly when it belongs to the true language, and it is entailed by the evidence, $\den{\sigma} \subseteq \den{a}$, exactly when it belongs to every language in $\C$ containing $S$ --- what Kleinberg and Mullainathan call the \emph{closure} $\langle S \rangle$. Empirical novelty is thus $a \notin S$, and logical novelty $a \notin \langle S \rangle$. For a finite collection, Kleinberg and Mullainathan generate from $\langle S \rangle \setminus S$ once $\langle S \rangle$ is infinite \cite[\S6]{km24}. Each such output is empirically novel but entailed by the evidence, so it bets against no live answer, and their guarantee for finite collections is achieved without a single logically novel prediction. The same is true in our setting, where environments need not enumerate the target: the token generator that names some string in $\langle S \rangle \setminus S$ $e$-generates along every environment, since the live answers eventually are exactly those of the languages containing the true one, so that $\langle S \rangle$ eventually equals the true language (Lemma~\ref{lem:finite-consistent}). No generator, token or otherwise, does better: no finite collection of languages is $\ell$-generable (Proposition~\ref{prop:finite-imp} in Appendix~\ref{app:finite}).

\section{When Logical Generation Is Possible}
\label{sec:top}

Logical novelty mentions only information states and predicted propositions, so whether a question is $\ell$-generable does not depend on how the evidence is labeled: any relabeling of tokens that preserves their content puts histories in correspondence with the same information states. Empirical novelty is different. Replace each token $a$ by infinitely many copies $(a, n)$ with the same content. This changes nothing about what an inquirer can know --- the information states and the topology are identical --- but a token generator can now satisfy empirical novelty forever by re-issuing fresh copies of evidence it has already seen. Whether a question is $e$-generable can therefore depend on how the evidence is labeled (Appendix~\ref{app:cond}); whether it is $\ell$-generable cannot. The conditions below go further: they depend on the evidence only through the topology $\Top$ it induces.

\paragraph{Underdetermination.} Let us say the evidence \emph{locks} at $w$ if some history $\sigma$ for $w$ has $\den{\sigma} \subseteq Q_w$: the evidence conclusively verifies the true answer.

\begin{proposition}[Locking defeats logical generation]
    \label{prop:lock}
    The evidence locks at $w$ iff $w \in \intr(Q_w)$, and if it locks at $w$, no generator $\ell$-generates at $w$. Hence, if $\Qu$ is $\ell$-generable, every answer has an empty interior.
\end{proposition}

Once the evidence has conclusively verified the answer, everything the answer implies is already implied by the evidence, so there is nothing left to predict. We take this to be the criterion drawing the line correctly rather than an artifact of the notation: where the truth can be conclusively verified, what remains is not prediction but deriving consequences of something already established. Logical generation presupposes that the true answer is never conclusively verified, which is a precondition for ampliative prediction. False answers may still be refuted along the way.

\paragraph{Predictions that outrun the evidence.} Empty interior is not quite strong enough for the converse. It says the evidence never entails the true answer, but not that the answer has verifiable consequences the evidence does not already entail. For worlds $u, v \in W$, write $u \preceq v$ iff every open set containing $u$ also contains $v$: every observation true at $u$ is true at $v$. We call this the \emph{specialization preorder}. For an answer $Q$, let ${\up}Q = \{v : u \preceq v \text{ for some } u \in Q\}$ be its upward closure. Then ${\up}Q$ is the intersection of all open sets containing $Q$, the weakest proposition that entails every valid prediction for $Q$.

\begin{definition}[Local richness]
    \label{def:rich}
    $\Qu$ is \emph{locally rich} iff for every $w$ and every history $\sigma$ for $w$ there is an open $U$ with $Q_w \subseteq U$ and $\den{\sigma} \not\subseteq U$: at every stage, some valid prediction is not already entailed.
\end{definition}

Recall that a topology is called $T_1$ if, for any two distinct worlds $u$ and $v$, some open set contains $u$ but not $v$; equivalently, every singleton is closed \cite{Munkres2000Topology}. In evidential terms, from the standpoint of any world, any different world can eventually be ruled out: some observation true at $u$ is false at $v$.

\begin{proposition}[Local richness is topological]
    \label{prop:rich}
    $\Qu$ is locally rich iff $w \notin \intr({\up}Q_w)$ for every $w$. If $\Top$ is $T_1$, then ${\up}Q = Q$ for every $Q \in \Qu$, and local richness coincides with the absence of locking. In general,
    \[
        \text{$\ell$-generable} \;\subsetneq\; \text{locally rich} \;\subsetneq\; \text{no world locks}.
    \]
\end{proposition}

The first inclusion is strict even in $T_1$ spaces (Example~\ref{ex:parity} in Appendix~\ref{app:beyond}). The second is strict only outside $T_1$: local richness fails when, near the truth, every world consistent with the evidence shows at least as much as some world in the true answer. This is characteristic of nested hypotheses, and $T_1$ fails exactly when one world's observations are contained in another's, which is the formal signature of learning from positive data, the setting of \cite{gold67} and \cite{km24}. There, if every language consistent with the data contains the target language, any prediction valid for the target language is already entailed; an ascending chain of languages is not locally rich although no world locks (Example~\ref{ex:chain} in Appendix~\ref{app:km}).

\paragraph{The binary characterization.} Local richness supplies a valid novel prediction for each answer separately, but a generator sees only the history and must commit without knowing which live answer holds. When there are only two answers and both remain consistent with the evidence, Proposition~\ref{prop:risk} says any logically novel prediction is valid for at most one of them, so a successful generator must implicitly identify the truth. We use the standard characterization of identifiability: since $\Iw$ is countable, a question is identifiable in the limit iff every answer is a countable union of locally closed sets, that is, of sets $U \cap F$ with $U$ open and $F$ closed \cite{kelly96,bgs15} (Proposition~\ref{fact:id}).

\begin{theorem}[Binary characterization]
    \label{prop:binary}
    If $\Qu$ is identifiable and locally rich, then $\Qu$ is $\ell$-generable. For a binary question $\Qu = \{Q_1, Q_2\}$, the converse also holds: $\Qu$ is $\ell$-generable iff it is identifiable and locally rich.
\end{theorem}

In general the two criteria come apart; only on binary questions does one imply the other.

\begin{theorem}[Generation and identification]
    \label{prop:indep}
    \leavevmode
    \begin{enumerate}
        \itemsep0em
        \item[(i)] All four combinations of identifiability in the limit and $\ell$-generability occur.
        \item[(ii)] On binary questions, $\ell$-generability implies identifiability, and strictly.
    \end{enumerate}
\end{theorem}

The witnesses for (i) are collected in Appendix~\ref{app:cells}. For the strictness in (ii), any collection of two languages is identifiable (Lemma~\ref{lem:finite-id}) but not $\ell$-generable (Proposition~\ref{prop:finite-imp}). When $L_1 \subsetneq L_2$, the failure is not one of locking, since worlds enumerating $L_1$ remain consistent with $L_2$ forever, but of local richness: every world shows at least as much as a world enumerating $L_1$, so every valid prediction for $L_1$ is already entailed.

\paragraph{Rich spaces of worlds.} When the space of worlds is topologically rich, the binary characterization has a strong consequence. It rests on a fact about identification alone, in the spirit of \cite{kelly96}. A space is \emph{Baire} if no non-empty open set is a countable union of nowhere dense sets. The Cantor space, $\mathbb{R}^n$, and every complete metric space are Baire, while the rationals $\mathbb{Q}$ are not \cite{Oxtoby1980}.

\begin{lemma}[Identification on Baire spaces]
    \label{lem:baire-id}
    If $(\W, \Top)$ is a Baire space, then every identifiable question has an answer with non-empty interior.
\end{lemma}

On a Baire space, then, an identifiable question always has worlds at which the evidence conclusively verifies the truth. By Proposition~\ref{prop:lock}, a question with such worlds is not $\ell$-generable, so on Baire spaces the $\ell$-generable questions are all unidentifiable. This is not a tension between generation and identification. It arises because $\ell$-generability demands success at every world, including worlds where the truth is conclusively verified and nothing is left to predict. For instance, the question $\{\{x\}, \W \setminus \{x\}\}$ on the Cantor space is identifiable, and at $x$, where the truth is never conclusively verified, a generator predicting ``not $y$'' for some $y \neq x$ consistent with the evidence succeeds, though at every other world the evidence locks. For the same reason, on a Baire space, the conditions of the first half of Theorem~\ref{prop:binary} are never jointly satisfied: an identifiable question has an answer with non-empty interior, so it cannot be locally rich.

\begin{corollary}[Binary questions on Baire spaces]
    \label{cor:baire}
    If $(\W, \Top)$ is a Baire space, no binary question is $\ell$-generable.
\end{corollary}

Questions with an answer the evidence conclusively verifies at some world fail for the trivial reason of Proposition~\ref{prop:lock}. The force of the corollary is that the remaining binary questions, on which the truth is never conclusively verified and prediction would seem to have room, fail too: on a Baire space they are not even identifiable. This depends on the space. On the rationals $\mathbb{Q}$, which are not Baire, there is a binary question whose answers are never conclusively verified that is both identifiable and $\ell$-generable (Example~\ref{ex:rationals} in Appendix~\ref{app:cells}).

On Baire spaces, logically novel prediction requires a question with at least three answers, and the question must be unidentifiable. Three answers can suffice: Appendix~\ref{app:beyond} gives a three-answer question on the Cantor space that is $\ell$-generable but not identifiable. Its generator never settles on which answers to exclude: at some worlds it alternates forever between two kinds of prediction, one ruling out each of two answers, always validly. On spaces that are not Baire, the criteria can coexist, as the rationals example shows; on a countable space in which the evidence separates worlds ($\Top$ is $T_1$), every question is identifiable. A sufficient condition for $\ell$-generability via countable covers is given in Appendix~\ref{app:beyond}, but the three-answer example shows it is far from necessary, and an exact characterization for questions with three or more answers remains open (Appendix~\ref{app:limits}).

\section{Discussion}
\label{sec:disc}

Benchmarks that check whether an output appears in the training corpus measure empirical novelty. That measurement does not establish that a system has committed to anything: as Section~\ref{sec:crit} notes, a prediction the evidence entails only restates what the evidence already establishes. Establishing commitment would require measuring logical novelty, quantifying not over the training data but over the hypotheses still consistent with it, which is a harder thing to know. In practice, logical novelty is relative to a space of hypotheses, so a benchmark that aims to measure it must say what that space is --- a family of known physical laws, say, or of simulators --- and treat what those hypotheses jointly entail as already given. Empirical novelty is also the wrong kind of measure: as Section~\ref{sec:top} shows, it can be satisfied by relabeling the evidence, so it tracks the presentation rather than the epistemic situation. Near-duplicates, paraphrases, and trivially transformed structures pass exact-match deduplication for an analogous reason. The finite-collection generator of \cite{km24} makes the point starkly (Section~\ref{sec:crit}): a generator that has narrowed a finite space of hypotheses, learning from positive data, down to its deductive core scores maximally on the weaker criterion and not at all on the stronger.

\paragraph{What logical generation requires of an inquiry.} The necessary conditions of Section~\ref{sec:top} are not conditions on the learner but properties of a question relative to the evidence. The absence of locking asks whether the evidence ever conclusively verifies the true answer. Local richness asks more: whether the evidence can separate the truth from worlds that show at least as much as some world in the true answer. The extra demand is a matter of how the evidence distinguishes worlds. It is automatic when the evidence separates worlds, and it fails characteristically when evidence is positive and hypotheses are nested, which is precisely the regime of language learning. Together, the conditions say that logical generation requires an inquiry into a matter that is never closed, in which the evidence does not leave the truth hidden beneath richer alternatives. The limits studied in the language-generation literature concern how well generation can be done, in breadth and coverage; these concern when it is not trivial.

\paragraph{Realism, instrumentalism, and AI in science.} The duality between identification ($L(\sigma) \subseteq Q_w$) and logical generation ($Q_w \subseteq G(\sigma)$) mirrors the divide between scientific realism \cite{putnam1975mathematics, psillos1999scientific}, which seeks to learn a governing law, and predictive instrumentalism \cite{rowbottom2019instrument}, which seeks reliable ampliative predictions without a full explanatory theory. The predictions in question carry an unusual kind of risk. Popper's bold conjectures were universal laws, refutable but never verifiable \cite{popper59}; the predictions of a logical generator are the reverse, verifiable but generally not refutable, and what makes them bold is not exposure to refutation but that the evidence in hand does not guarantee them. The divide is echoed in debates over whether systems such as AlphaFold~\cite{AlphaFold2021} must yield interpretable laws to count as scientific successes. Theorem~\ref{prop:indep} shows that, as idealized criteria, the two are independent: solvability under one settles nothing about solvability under the other. They converge only on binary questions, where any $\ell$-generator yields an identifier. On topologically rich spaces of worlds, a binary question whose answer is never conclusively verified is not identifiable (Lemma~\ref{lem:baire-id}), and so admits no logically novel generation at all. Success by prediction, in this idealized sense, requires questions with many possible answers.

\paragraph{Relation to the generation literature.} Our binary characterization parallels Kalavasis, Mehrotra, and Velegkas \cite{kmv25}, who show that for generators with decidable membership, including next-token predictors, generation with \emph{breadth} is possible exactly for collections identifiable in the limit. There, breadth forces identification by demanding coverage of the target; here, logical novelty forces it on binary questions by demanding commitment. Both lines find that negative examples help: negative evidence makes the specialization preorder trivial on answers, so the positive-data obstruction to local richness disappears. Kleinberg and Wei \cite{kw25} recast Angluin's condition as the $T_D$ separation property of a suitable space, echoing \cite[Cor.~2]{bgs15}: a space is learnable, in the sense that its finest question is identifiable, iff it is countable and $T_D$. Whether the two topological pictures coincide we leave open.

\paragraph{Conclusion.} Validity and novelty, the standard by which generative models are judged to be learning, admit a reading on which novelty means only that an output is unobserved, and a reading on which it means the output is not already guaranteed by the evidence. Only the second involves a generator in genuine inductive commitment. Evaluating generative AI in science by that standard means stating the hypotheses against which novelty is measured, and expecting ampliative generation only for questions that remain unsettled and, on rich spaces of worlds, have many possible answers.

\bibliographystyle{plain}
\bibliography{references}

\appendix

\section{Limitations}
\label{app:limits}

\paragraph{From criteria to evaluation practice.} The mapping from these criteria to evaluation practice is an interpretive claim about what benchmarks measure, not a formal theorem. Real benchmarks measure other things too, and the argument of Section~\ref{sec:disc} applies to the extent that they approximate the validity-and-novelty standard.

\paragraph{Questions as partitions.} Questions are treated as countable partitions. Relaxing this to families of hypotheses ordered by entailment is where retreating to a weaker hypothesis --- the move underlying the strategy in \cite{km24} --- becomes directly expressible as a coarsening of hypotheses, and where breadth and mode collapse (corresponding to the boldness of $G(\sigma)$) are properly studied.

\paragraph{Noise and computability.} Environments are noise-free, listing only evidence true at the actual world; the statistical topology of \cite{gk17} is the natural setting for relaxing this. Our results are also information-theoretic; effective versions, in which learners and generators must be computable, are open.

\paragraph{Success at every world.} A natural relaxation of $\ell$-generability requires success only at worlds where the truth is never conclusively verified. Under it, Lemma~\ref{lem:baire-id} no longer excludes identifiable questions (see the example following it), and which of our results survive is open.

\paragraph{A full characterization.} We characterize $\ell$-generability exactly for binary questions (Theorem~\ref{prop:binary}) and give a sufficient condition via $\ell$-rich locally closed covers (Theorem~\ref{prop:lrich-cover}), but Lemma~\ref{lem:nwd} and Example~\ref{ex:three} show that the latter is far from necessary. A characterization for arbitrary countable partitions remains open. The standard locking-set argument applied to an $\ell$-generator yields a countable cover of $\W$ by sets of the form $C \cap V$, with $C$ locally closed and $V$ the set of worlds at which the generator's predictions remain valid; Theorem~\ref{prop:lrich-cover} amounts to demanding $C \subseteq V$, and the obstruction is that $V$ is built from unions of answers and need have no topological structure. Example~\ref{ex:three} suggests organizing a characterization around \emph{modes} of prediction (families of answers that jointly admit novel valid predictions at every stage), with success meaning that the generator eventually uses only modes containing the true answer.

\section{The Topological Framework}
\label{app:kelly}

Let us first state a useful property.

\begin{lemma}[Diligence reaches every neighborhood]
    \label{lem:dil}
    If $U$ is open, $w \in U$, and $\varepsilon$ is an environment for $w$, then there is $t_0$ such that $\den{\varepsilon|t} \subseteq U$ for all $t \geq t_0$.
\end{lemma}

In the learning-theoretic topology of Kelly \cite{kelly96,gk17}, a proposition $P \subseteq \W$ is \emph{verifiable with certainty} if there is a method that, along every environment for every world in $P$, eventually announces $P$, and never announces $P$ at any stage of an environment for a world outside $P$. The evidence \emph{conclusively verifies} $P$ at a history $\sigma$ if $\den{\sigma} \subseteq P$, and \emph{conclusively refutes} it if $\den{\sigma} \cap P = \emptyset$.

\begin{proposition}[Verifiability with certainty]
    \label{prop:verif}
    A proposition is verifiable with certainty iff it is open in $\Top$.
\end{proposition}
\begin{proof}
    If $P$ is open, announce $P$ as soon as $\den{\sigma} \subseteq P$; by Lemma~\ref{lem:dil} this eventually happens along every environment for a world in $P$, and it never happens along an environment for a world outside $P$. Conversely, suppose a verifier announces $P$ at a history $\sigma$ for some world. Every $v \in \den{\sigma}$ has an environment beginning with $\sigma$: append an enumeration of $\Ev_v$, with repetitions if $\Ev_v$ is finite. Along it the verifier also announces $P$ at $\sigma$, so $v \in P$. Hence $\den{\sigma} \subseteq P$. Since the verifier announces $P$ at some history for each world in $P$, $P$ is the union of such information states, and so is open.
\end{proof}

Consequently, the interior $\intr(Q)$ of an answer $Q \in \Qu$ is the set of worlds at which the evidence conclusively verifies $Q$ at some finite stage, and the closure $\cl{Q}$ is the set of worlds at which no history for that world conclusively refutes $Q$, that is, at which every information state consistent with the world still meets $Q$.

\begin{proposition}[{\cite[Thm.~2]{bgs15}; see also \cite{kelly96}}]
    \label{fact:id}
    A question $\Qu$ is identifiable in the limit iff every answer is a countable union of locally closed sets, equivalently iff every answer is \emph{verifiable in the limit}: some method, along every environment for a world in the answer, eventually announces it at every stage, and along no environment for a world outside the answer does so \cite[Thm.~1]{bgs15}. When $\W = 2^{\omega}$ with the usual topology, the countable unions of locally closed sets are exactly the $\mathbf{\Sigma}^0_2$ sets.
\end{proposition}

The characterization is stated in \cite{bgs15} for epistemic spaces, which are $T_0$, with countably many observables and with data streams as in Section~\ref{sec:model}; here $\Qu$ is countable and $\Iw$ is countable since $\Ev$ is. It transfers to our setting, where distinct worlds may be indistinguishable (as with two enumerations of the same language). Open sets, closed sets, and hence countable unions of locally closed sets are unions of classes of indistinguishable worlds. If every answer is such a union, the question passes to the $T_0$ quotient: since indistinguishable worlds have the same environments, a learner for the quotient question is a learner for $\Qu$, and conversely. If an answer splits a class, containing $u$ but not an indistinguishable $v$, then the question is not identifiable, since $u$ and $v$ have the same environments and an identifier would have to output a proposition inside $Q_u \cap Q_v = \emptyset$ that contains $u$; and that answer is not a countable union of locally closed sets either.

\section{Conditional Validity and Relabeling}
\label{app:cond}

\begin{remark}[Nomological vs.\ conditional validity]
    \label{rem:cond-val}
    Validity in Definition~\ref{def:gen} requires $Q_w \subseteq G(\sigma)$ rather than merely $w \in G(\sigma)$: a valid prediction must be a law-like (nomological) consequence of the true answer $Q_w$, not an accidental feature of $w$ orthogonal to the question $\Qu$ under investigation. One may naturally relax unconditional entailment to \emph{conditional validity} given the observed history,
    \[
        Q_w \cap \den{\sigma} \subseteq G(\sigma),
    \]
    reflecting the familiar deductive-nomological schema \cite{hempel48} in which a general answer $Q_w$ yields specific predictions only in conjunction with initial or auxiliary conditions $\sigma$. In the language-learning instantiation of \cite{km24}, the two conditions coincide for token predictions and every history $\sigma$ consistent with $L$ ($\W_L \cap \den{\sigma} \subseteq \den{a} \iff a \in L \iff \W_L \subseteq \den{a}$). More generally, no hedging (Proposition~\ref{prop:risk}) holds verbatim under conditional validity, since the sets $Q \cap \den{\sigma}$ for live answers $Q$ cover $\den{\sigma}$, and the impossibility of $\ell$-generation under locking (Proposition~\ref{prop:lock}) goes through unchanged, since $\den{\sigma} \subseteq Q_w$ gives $Q_w \cap \den{\sigma} = \den{\sigma}$. We state the remaining results for nomological validity. Their conditional analogues, obtained by replacing $Q_w \subseteq U$ by $Q_w \cap \den{\sigma} \subseteq U$ in the definitions of local richness (Definition~\ref{def:rich}) and of $\ell$-rich sets (Definition~\ref{def:lrich-lc}), all hold with the same proofs, except that the topological form of local richness in Proposition~\ref{prop:rich} becomes: $\den{\sigma} \not\subseteq {\up}(Q_w \cap \den{\sigma})$ for every history $\sigma$ for $w$. This still coincides with the absence of locking when $\Top$ is $T_1$.
\end{remark}

\begin{remark}[Relabeling]
    \label{rem:dup}
    Let $\Ev' = \Ev \times \mathbb{N}$ with $\den{(a,n)} = \den{a}$. Then $\Ev$ and $\Ev'$ induce the same $\Iw$ and the same $\Top$. Suppose that $\Ev_w$ is finite and consider an environment that issues every token available at $w$. Validity forces a token generator to name some $g(\sigma) \in \Ev_w$, so empirical novelty eventually becomes unsatisfiable over $\Ev$; over $\Ev'$ it can be satisfied forever by fresh copies. For a concrete question, let $\W = \{w\}$, $\Ev = \{a\}$ with $\den{a} = \W$, and $\Qu = \{\W\}$. Over $\Ev$, the only token is $a$, which is observed from the first stage on, so no token generator $e$-generates; over $\Ev'$, the token generator naming a copy $(a, n)$ not yet in $\sigma$ $e$-generates. Logical novelty, which refers only to information states and open sets, is unaffected: here no generator $\ell$-generates over either vocabulary, and in general a relabeling that preserves content never changes $\ell$-generability (Section~\ref{sec:top}).
\end{remark}

\section{The Language-Learning Instantiation}
\label{app:km}

Let $X$ be a countable ground set of strings and $\C$ a countable collection of infinite subsets $L \subseteq X$. To cast \cite{km24} into the framework of Section~\ref{sec:model}, let $\W$ be the set of all infinite sequences (enumerations) $e \in X^{\mathbb{N}}$ such that $\ran(e) \in \C$. Set the evidence tokens to be $\Ev = X$, with valuation $\den{a} = \{e \in \W : a \in \ran(e)\}$. For any world $e \in \W$, we have $\Ev_e = \ran(e)$, and every enumeration $e$ is a diligent environment for itself. The empirical question is the partition $\Qu_{\C} = \{\W_L : L \in \C\}$, where $\W_L = \{e \in \W : \ran(e) = L\}$.

For any history $\sigma = (a_1, \dots, a_t)$ with underlying sample set $S = \{a_1, \dots, a_t\}$, the information state is $\den{\sigma} = \{e \in \W : S \subseteq \ran(e)\}$; it depends only on $S$, and we also write it $\den{S}$. Validity of a token $a \in X$ at $e \in \W_L$ is
\[
    \W_L \subseteq \den{a} \iff a \in L.
\]
Recall from \cite{km24} that the \emph{closure} of a finite sample $S$ in $\C$ is the intersection of all candidate languages containing $S$:
\[
    \langle S \rangle := \bigcap \{L \in \C : S \subseteq L\}.
\]
Then $\den{\sigma} \subseteq \den{a}$ holds iff every $e \in \W$ with $S \subseteq \ran(e)$ satisfies $a \in \ran(e)$, which holds iff $a \in \langle S \rangle$. Thus, for token generators:
\begin{itemize}
    \itemsep0em
    \item \textbf{Empirical novelty} ($g(\sigma) \notin \sigma$) is $a \notin S$.
    \item \textbf{Logical novelty} ($\den{\sigma} \not\subseteq \den{a}$) is $a \notin \langle S \rangle$.
\end{itemize}
In particular, diligence of an environment for $e \in \W_L$ says that every $a \in L$ eventually lies in the closure of the sample, not that it is eventually presented. Restricted to environments that enumerate the target language, $e$-generation by token generators is exactly generation in the limit in the sense of \cite{km24}, whose main theorem thus says that $\Qu_{\C}$ is $e$-generable over such environments for every countable $\C$. Whether every countable collection remains $e$-generable along all environments in our sense, which need only make each string of the target eventually entailed, we leave open; for finite collections it does (Section~\ref{sec:crit}). For a single language $\C = \{L\}$, the unique answer $\W$ is open, so the evidence locks everywhere and no generator $\ell$-generates, while emitting unobserved elements of $L$ $e$-generates.

\paragraph{The topology is not $T_1$.} Here $u \preceq v$ iff every basic neighborhood $\den{S}$ of $u$ contains $v$, that is, iff $\ran(u) \subseteq \ran(v)$: the specialization preorder is inclusion of languages, which is why positive data produce a non-$T_1$ topology; distinct enumerations of the same language are even indistinguishable (cf.\ Appendix~\ref{app:kelly}). Hence
\[
    {\up}\W_L = \{v \in \W : L \subseteq \ran(v)\},
\]
the worlds whose language contains $L$. Every valid prediction for $L$, token or open, holds throughout ${\up}\W_L$, so a valid prediction can be logically novel at $\sigma$ only if some language consistent with $S$ fails to contain $L$.

\begin{example}[No locking, not locally rich]
    \label{ex:chain}
    Let $\C = \{L_n : n \geq 1\}$ be a strictly ascending chain $L_1 \subsetneq L_2 \subsetneq \cdots$ of infinite languages. No world locks: any finite $S \subseteq L_n$ lies in $L_{n+1}$ as well, so $\den{S} \not\subseteq \W_{L_n}$. But $\Qu_{\C}$ is not locally rich. Fix $e \in \W_{L_n}$ and a finite $S \subseteq L_n$ containing some element of $L_n \setminus L_{n-1}$ (any $S \subseteq L_1$ if $n = 1$). Every language consistent with $S$ is some $L_m$ with $m \geq n$, which contains $L_n$, so $\den{S} \subseteq {\up}\W_{L_n}$ and no valid prediction is logically novel at $S$.
\end{example}

\section{Finite Collections of Languages}
\label{app:finite}

We prove the claims of Sections~\ref{sec:crit} and~\ref{sec:top} about finite collections of languages.

\begin{proposition}[No finite collection of languages is $\ell$-generable]
    \label{prop:finite-imp}
    If $\C$ is a non-empty finite collection of languages, then $\Qu_{\C}$ is not $\ell$-generable, even by generators making arbitrary verifiable predictions.
\end{proposition}

Both the proposition and the identifiability of finite collections rest on the following lemma.

\begin{lemma}[Eventual consistency]
    \label{lem:finite-consistent}
    Let $\C$ be finite, $L \in \C$, and $\varepsilon$ an environment for a world in $\W_L$, with $S_t$ the sample of $\varepsilon|t$. There is $t_0$ such that for all $t \geq t_0$, the languages in $\C$ consistent with $S_t$ are exactly those $L' \in \C$ with $L \subseteq L'$.
\end{lemma}
\begin{proof}
    For each $L' \in \C$ with $L \not\subseteq L'$, choose $a_{L'} \in L \setminus L'$. Since $a_{L'} \in \Ev_e$ for every world $e \in \W_L$, diligence gives a stage after which $\den{\varepsilon|t} \subseteq \den{a_{L'}}$, that is, $a_{L'} \in \langle S_t \rangle$, so every language consistent with $S_t$ contains $a_{L'}$ and $L'$ is inconsistent with $S_t$. As $\C$ is finite, there is $t_0$ after which every such $L'$ is inconsistent. Conversely, $S_t \subseteq L \subseteq L'$ for every $L' \supseteq L$.
\end{proof}

\begin{lemma}[Finite collections are identifiable]
    \label{lem:finite-id}
    If $\C$ is finite, then $\Qu_{\C}$ is identifiable in the limit.
\end{lemma}
\begin{proof}
    Fix an enumeration of $\C$, and let $L(\sigma) = \W_{L^*}$, where $L^*$ is the first $\subseteq$-minimal language in $\C$ consistent with the sample of $\sigma$ (and $L(\sigma) = \W$ if there is none). By Lemma~\ref{lem:finite-consistent}, along any environment for a world $e \in \W_L$ the consistent languages are eventually exactly the supersets of $L$ in $\C$, whose unique $\subseteq$-minimal element is $L$. Hence eventually $L(\varepsilon|t) = \W_L$, and $e \in \W_L = Q_e$.
\end{proof}

\begin{proof}[Proof of Proposition~\ref{prop:finite-imp}]
    Fix $L \in \C$ and an environment $\varepsilon$ for a world in $\W_L$. By Lemma~\ref{lem:finite-consistent}, for all $t \geq t_0$ every world $v \in \den{\varepsilon|t}$ has $\ran(v) \supseteq L$, so $\den{\varepsilon|t} \subseteq {\up}\W_L$ by Appendix~\ref{app:km}. Any valid prediction $G(\varepsilon|t)$ is an open set containing $\W_L$, hence containing ${\up}\W_L$ and so $\den{\varepsilon|t}$. No valid prediction can be logically novel after $t_0$, so no generator $\ell$-generates at any world in $\W_L$.
\end{proof}

\section{Cantor-Space Examples and Questions Beyond Binary}
\label{app:beyond}

In the examples in this appendix, $\W = 2^{\omega}$, the evidence tokens are the finite binary strings, and each token $\tau$ is observable exactly on the cylinder $[\tau]$ of sequences extending $\tau$. Every non-empty information state is a cylinder, and $\Top$ is the usual (Baire, $T_1$) topology of the Cantor space.

\begin{example}[Locally rich, not $\ell$-generable]
    \label{ex:parity}
    Let $\Qu = \{Q_1, Q_2\}$, where $Q_1$ is the set of sequences with finitely many $1$s and $Q_2$ its complement. Every cylinder $[\tau]$ contains $\tau 0^{\omega} \in Q_1$ and $\tau 1^{\omega} \in Q_2$, so both answers are dense with empty interior and no world locks. As the Cantor space is $T_1$, $\Qu$ is locally rich by Proposition~\ref{prop:rich}; explicitly, at $[\tau]$ the open set $\W \setminus \{\tau 1^\omega\}$ is a valid, novel prediction for $Q_1$. But $Q_2$ is $\mathbf{\Pi}^0_2$-complete \cite[\S23.A]{kechris95}, hence not $\mathbf{\Sigma}^0_2$, so $\Qu$ is not identifiable (Proposition~\ref{fact:id}), and by Theorem~\ref{prop:binary} it is not $\ell$-generable. (Corollary~\ref{cor:baire} gives the same conclusion directly.)
\end{example}

The following sufficient condition handles questions with any number of answers, in an arbitrary space of worlds.

\begin{definition}[$\ell$-rich locally closed set]
    \label{def:lrich-lc}
    A locally closed set $C = U \cap F$ is \emph{$\ell$-rich} if for every history $\sigma$ with $\den{\sigma} \subseteq U$ and $C \cap \den{\sigma} \neq \emptyset$, there is an open $V$ such that $\den{\sigma} \not\subseteq V$ and $Q_w \subseteq V$ for all $w \in C \cap \den{\sigma}$.
\end{definition}

\begin{theorem}[Sufficient condition via $\ell$-rich covers]
    \label{prop:lrich-cover}
    If $\W = \bigcup_{n \in \mathbb{N}} C_n$ is a countable union of $\ell$-rich locally closed sets, then $\Qu$ is $\ell$-generable.
\end{theorem}

When $\Qu$ is identifiable and locally rich, each answer is a countable union of locally closed sets (Proposition~\ref{fact:id}), and these are automatically $\ell$-rich, so Theorem~\ref{prop:lrich-cover} recovers the first half of Theorem~\ref{prop:binary}. The condition is, however, far from necessary.

\begin{lemma}[$\ell$-rich locally closed sets are nowhere dense]
    \label{lem:nwd}
    Every $\ell$-rich locally closed set is nowhere dense in $(\W, \Top)$. Hence if $(\W, \Top)$ is a Baire space, no question satisfies the hypothesis of Theorem~\ref{prop:lrich-cover}.
\end{lemma}

\begin{example}[$\ell$-generable without an $\ell$-rich locally closed cover]
    \label{ex:three}
    Let $\Qu = \{P, M, R\}$, where $P$ is the set of sequences with finitely many $1$s, $M$ the set of sequences with finitely many $0$s, and $R$ the rest. All three answers are dense, and $P$ and $M$ are countable. For $x \in \W$, the open set $\W \setminus \{x\}$ is a valid prediction at $w$ iff $x \notin Q_w$: it predicts that the true answer is not the one containing $x$. Let $\tau$ be the longest cylinder token in $\sigma$. The generator predicts $\W \setminus \{x\}$ for some $x \in M \cap \den{\sigma}$ (``not $M$'') if $\tau$ is empty or ends in $0$, and for some $x \in P \cap \den{\sigma}$ (``not $P$'') otherwise. Every prediction is logically novel; at worlds in $P$ the generator eventually always says ``not $M$'', at worlds in $M$ eventually always ``not $P$'', and at worlds in $R$ it alternates between the two forever, always validly. So $\Qu$ is $\ell$-generable. It is not identifiable in the limit, and by Lemma~\ref{lem:nwd} it has no $\ell$-rich locally closed cover.
\end{example}

A locally closed cover encodes convergence to a single index (the least active index in the proof of Theorem~\ref{prop:lrich-cover}), whereas the generator of Example~\ref{ex:three} does not settle even on a set of excluded answers, let alone on a prediction. Logical generation is in this sense a \emph{behaviorally correct} criterion \cite{casesmith83}, and a characterization must accommodate predictions whose content never stabilizes.

\section{The Four Combinations}
\label{app:cells}

Every combination of identifiability and $\ell$-generability occurs:
\begin{center}
    \small
    \begin{tabular}{l|l|l}
                         & $\ell$-generable                   & not $\ell$-generable                                                  \\ \hline
        identifiable     & rationals (Ex.~\ref{ex:rationals}) & two languages (Lem.~\ref{lem:finite-id}, Prop.~\ref{prop:finite-imp}) \\
        not identifiable & three answers (Ex.~\ref{ex:three}) & parity (Ex.~\ref{ex:parity})                                          \\
    \end{tabular}
\end{center}
By Lemma~\ref{lem:baire-id} and Proposition~\ref{prop:lock}, the top-left cell requires a space of worlds that is not Baire.

\begin{example}[Identifiable and $\ell$-generable]
    \label{ex:rationals}
    Let $\W = \mathbb{Q} \cap [0,1]$, with a token for each open interval $I$ with rational endpoints and $\den{I} = I \cap \W$, so that $\Top$ is the usual subspace topology: countable, $T_1$, and without isolated points. Let $Q_1$ be the dyadic rationals in $\W$ and $Q_2 = \W \setminus Q_1$. Both answers are dense, so no world locks, and as $\Top$ is $T_1$ the question is locally rich (Proposition~\ref{prop:rich}). Fix an enumeration $\W = \{q_0, q_1, \dots\}$.

    \emph{Identification.} Let $L(\sigma) = \{q_k\}$ for the least $k$ with $q_k \in \den{\sigma}$ ($L(\sigma) = \W$ if $\den{\sigma} = \emptyset$). At $w = q_n$, the set $\W \setminus \{q_0, \dots, q_{n-1}\}$ is an open neighborhood of $w$, so by Lemma~\ref{lem:dil} the information state eventually excludes $q_0, \dots, q_{n-1}$ while containing $w$, and $L(\varepsilon|t) = \{w\} \subseteq Q_w$ from then on. The learner identifies not just the answer but the world.

    \emph{Generation.} If $L(\sigma) = \{q_k\}$ with $q_k \in Q_i$, let $G(\sigma) = \W \setminus \{x\}$ for the first $x \in Q_{3-i} \cap \den{\sigma}$ (and $G(\sigma) = \W$ if $\den{\sigma} = \emptyset$), which exists since $Q_{3-i}$ is dense and $\den{\sigma}$ is a non-empty open set. Each $G(\sigma)$ is open, since singletons are closed; it is logically novel since $x \in \den{\sigma} \setminus G(\sigma)$; and once $L$ has converged to $\{w\}$, it is valid, since $x \notin Q_w$. The generator is the construction in the proof of Theorem~\ref{prop:binary}, applied to this learner.
\end{example}

On a countable space in which the evidence separates worlds, every question is identifiable: singletons are closed, so every answer is a countable union of locally closed sets.

\section{Proofs}
\label{app:proofs}

\begin{proof}[Proof of Lemma~\ref{lem:dil}]
    As $\Iw$ is a basis, there is a history $\sigma = (a_1, \dots, a_k)$ with $w \in \den{\sigma} \subseteq U$; since $w \in \den{\sigma}$, each $a_i \in \Ev_w$. By diligence there are stages $t_1, \dots, t_k$ with $\den{\varepsilon|t_i} \subseteq \den{a_i}$. Let $t_0 = \max_i t_i$. As information states only shrink, $\den{\varepsilon|t} \subseteq \bigcap_i \den{a_i} = \den{\sigma} \subseteq U$ for all $t \geq t_0$.
\end{proof}

\begin{proof}[Proof of Proposition~\ref{prop:risk}]
    Each $v \in \den{\sigma}$ lies in its answer $Q_v$, which meets $\den{\sigma}$, so if every such answer is contained in $G(\sigma)$ then $v \in G(\sigma)$, whence $\den{\sigma} \subseteq G(\sigma)$. The equivalent form stated after the proposition is the contrapositive.
\end{proof}

\begin{proof}[Proof of Proposition~\ref{prop:lock}]
    If $\den{\sigma} \subseteq Q_w$ with $\sigma$ a history for $w$, then $w \in \den{\sigma}$, and $\den{\sigma}$ is basic open, so $w \in \intr(Q_w)$. Conversely if $w \in \intr(Q_w)$ there is an open $U$ with $w \in U \subseteq Q_w$; as $\Iw$ is a basis there is a history $\sigma$ with $w \in \den{\sigma} \subseteq U$, and $\sigma$ is a history for $w$.

    Now suppose $\den{\sigma_0} \subseteq Q_w$ with $\sigma_0$ a history for $w$, and let $\varepsilon$ be an environment for $w$. By Lemma~\ref{lem:dil} applied to the open set $\den{\sigma_0} \ni w$, there is $t_0$ with $\den{\varepsilon|t} \subseteq \den{\sigma_0}$ for all $t \geq t_0$. For any such $t$, validity gives $Q_w \subseteq G(\varepsilon|t)$ while $\den{\varepsilon|t} \subseteq Q_w$, so $\den{\varepsilon|t} \subseteq G(\varepsilon|t)$, contradicting logical novelty.

    Finally, if some answer $Q$ has non-empty interior, any $v \in \intr(Q)$ has $Q_v = Q$, so the evidence locks at $v$ and $\Qu$ is not $\ell$-generable.
\end{proof}

\begin{proof}[Proof of Proposition~\ref{prop:rich}]
    \emph{The upward closure.} We show ${\up}Q$ is the intersection of the open sets containing $Q$. If $v \in {\up}Q$, pick $u \in Q$ with $u \preceq v$; any open $U \supseteq Q$ contains $u$, hence $v$. If $v \notin {\up}Q$, then for each $u \in Q$ there is an open $U_u \ni u$ with $v \notin U_u$, and $\bigcup_{u \in Q} U_u$ is open, contains $Q$, and omits $v$. If $\Top$ is $T_1$, $\preceq$ is equality, so ${\up}Q = Q$.

    \emph{The characterization.} Some open $U \supseteq Q_w$ has $\den{\sigma} \not\subseteq U$ iff $\den{\sigma} \not\subseteq {\up}Q_w$. As $\sigma$ ranges over histories for $w$, $\den{\sigma}$ ranges over a neighborhood basis at $w$, so local richness holds at $w$ iff no basic neighborhood of $w$ lies inside ${\up}Q_w$, that is, iff $w \notin \intr({\up}Q_w)$.

    \emph{The inclusions.} Suppose $G$ $\ell$-generates and let $\sigma$ be a history for $w$. Extend $\sigma$ to an environment $\varepsilon$ for $w$ beginning with $\sigma$; there is $t^{*}$ such that $U = G(\varepsilon|t)$ satisfies $Q_w \subseteq U$ and $\den{\varepsilon|t} \not\subseteq U$ for $t \geq t^{*}$. Taking any such $t$ with $t \geq |\sigma|$ gives $\den{\varepsilon|t} \subseteq \den{\sigma}$, so $\den{\sigma} \not\subseteq U$, and $U$ witnesses local richness at $\sigma$. Next, since $Q_w \subseteq {\up}Q_w$, local richness gives $w \notin \intr(Q_w)$, so no world locks by Proposition~\ref{prop:lock}. In a $T_1$ space the converse holds because ${\up}Q_w = Q_w$. Strictness of the first inclusion is Example~\ref{ex:parity}; strictness of the second is Example~\ref{ex:chain}.
\end{proof}

\begin{proof}[Proof of Theorem~\ref{prop:binary}]
    First suppose $\Qu$, with any number of answers, is identifiable in the limit by $L$ and locally rich. For any history $\sigma$, if there is a unique answer $Q \in \Qu$ such that $\emptyset \neq L(\sigma) \cap \den{\sigma} \subseteq Q$, then $\sigma$ is a history for some world in $Q$, and local richness gives an open $U$ with $Q \subseteq U$ and $\den{\sigma} \not\subseteq U$; let $G(\sigma) = U$ (and $G(\sigma) = \W$ otherwise). For any $w$ and environment $\varepsilon$ for $w$, Definition~\ref{def:id} gives $t^{*}$ such that $w \in L(\varepsilon|t) \subseteq Q_w$ for all $t \geq t^{*}$. Since $w \in L(\varepsilon|t) \cap \den{\varepsilon|t}$, $Q_w$ is the unique answer containing $L(\varepsilon|t) \cap \den{\varepsilon|t}$, so $G(\varepsilon|t)$ is valid and logically novel for all $t \geq t^{*}$.

    Conversely, suppose $\Qu = \{Q_1, Q_2\}$ is $\ell$-generable by $G$. By Propositions~\ref{prop:rich} and~\ref{prop:lock}, $\Qu$ is locally rich and $\intr(Q_1) = \intr(Q_2) = \emptyset$. Thus both $Q_1$ and $Q_2$ are dense in $\W$ and meet every non-empty $\den{\sigma}$. For any $w$ and environment $\varepsilon$ for $w$, let $i$ be such that $Q_w = Q_i$, and let $t^{*}$ be the stage from Definition~\ref{def:gen}. For all $t \geq t^{*}$ with $\sigma = \varepsilon|t$, we have $Q_i \subseteq G(\sigma)$ and $\den{\sigma} \not\subseteq G(\sigma)$. Since both $Q_1$ and $Q_2$ meet $\den{\sigma}$, Proposition~\ref{prop:risk} implies that the other answer $Q_{3-i}$ cannot satisfy $Q_{3-i} \subseteq G(\sigma)$. Defining $L(\sigma) = Q_j$ whenever $Q_j \subseteq G(\sigma)$ and $Q_{3-j} \not\subseteq G(\sigma)$ (and $L(\sigma) = \W$ otherwise) gives $L(\varepsilon|t) = Q_i = Q_w$ for all $t \geq t^{*}$, identifying $\Qu$ in the limit.
\end{proof}

The Baire-space results rest on the following lemma.

\begin{lemma}[Locally closed sets with empty interior]
    \label{lem:lc-nwd}
    A locally closed set with empty interior is nowhere dense.
\end{lemma}
\begin{proof}
    Let $C = U \cap F$ with $\intr(C) = \emptyset$, and suppose a non-empty open $V$ satisfies $V \subseteq \cl{C}$. Then $V$ meets $C \subseteq U$, so $V \cap U$ is non-empty and open, and $V \cap U \subseteq \cl{C} \cap U \subseteq F \cap U = C$, as $\cl{C} \subseteq F$. This contradicts $\intr(C) = \emptyset$.
\end{proof}

\begin{proof}[Proof of Lemma~\ref{lem:baire-id}]
    Suppose $\Qu$ is identifiable. By Proposition~\ref{fact:id}, every answer is a countable union of locally closed sets, and as $\Qu$ is countable these countably many sets cover $\W$. A Baire space is not a countable union of nowhere dense sets, so one of them, $C \subseteq Q$ say, is not nowhere dense, and by Lemma~\ref{lem:lc-nwd} it has non-empty interior. Hence $\intr(Q) \supseteq \intr(C) \neq \emptyset$.
\end{proof}

\begin{proof}[Proof of Corollary~\ref{cor:baire}]
    An $\ell$-generable binary question is identifiable by Theorem~\ref{prop:binary}, so by Lemma~\ref{lem:baire-id} one of its answers has non-empty interior, contradicting Proposition~\ref{prop:lock}.
\end{proof}

\begin{proof}[Verification of the example after Lemma~\ref{lem:baire-id}]
    Let $Q_2 = \{x\}$ and $Q_1 = \W \setminus \{x\}$ on the Cantor space. $Q_1$ is open and $Q_2$ is closed, so both are locally closed and the question is identifiable (Proposition~\ref{fact:id}). At $x$, given a history with $\den{\sigma} = [\tau]$, predict $\W \setminus \{y\}$ for some $y \in [\tau] \setminus \{x\}$; it is open, contains $Q_2 = \{x\}$, and omits $y \in \den{\sigma}$, so it is valid and logically novel at every stage.
\end{proof}

\begin{proof}[Proof of Theorem~\ref{prop:lrich-cover}]
    Let $\W = \bigcup_{n \in \mathbb{N}} C_n$ where each $C_n = U_n \cap F_n$ ($U_n$ open, $F_n$ closed) is $\ell$-rich. For any history $\sigma$, say index $n$ is \emph{active} at $\sigma$ if $\den{\sigma} \subseteq U_n$ and $C_n \cap \den{\sigma} \neq \emptyset$. If some index is active at $\sigma$, let $n(\sigma)$ be the least active index and let $G(\sigma)$ be a witness $V$ from Definition~\ref{def:lrich-lc} applied to $C_{n(\sigma)}$ and $\sigma$ (and $G(\sigma) = \W$ if no index is active).

    Fix $w \in \W$ and an environment $\varepsilon$ for $w$, and let $n^*$ be the least $n$ such that $w \in C_n$. By Lemma~\ref{lem:dil} there is $t_0$ such that $\den{\varepsilon|t} \subseteq U_{n^*}$ for all $t \geq t_0$; as $w \in C_{n^*} \cap \den{\varepsilon|t}$, $n^*$ is active for all $t \geq t_0$. For each $m < n^*$, since $w \notin C_m = U_m \cap F_m$, either $w \notin U_m$ or $w \in \W \setminus F_m$. If $w \notin U_m$, then since $w \in \den{\varepsilon|t}$ for every $t$, $\den{\varepsilon|t} \not\subseteq U_m$ and $m$ is never active. If $w \in \W \setminus F_m$, which is open, Lemma~\ref{lem:dil} gives a stage $t_m$ after which $\den{\varepsilon|t} \subseteq \W \setminus F_m$, so $C_m \cap \den{\varepsilon|t} = \emptyset$ and $m$ is not active. As there are finitely many $m < n^*$, there is $t^{*} \geq t_0$ such that $n(\varepsilon|t) = n^*$ for all $t \geq t^{*}$. As $w \in C_{n^*} \cap \den{\varepsilon|t}$, Definition~\ref{def:lrich-lc} yields $Q_w \subseteq G(\varepsilon|t)$ and $\den{\varepsilon|t} \not\subseteq G(\varepsilon|t)$ for all $t \geq t^{*}$.
\end{proof}

\begin{proof}[Proof of Lemma~\ref{lem:nwd}]
    Let $C = U \cap F$ be $\ell$-rich. First, $\intr(C) = \emptyset$. Otherwise, as $\Iw$ is a basis, there is a history $\rho$ with $\emptyset \neq \den{\rho} \subseteq \intr(C) \subseteq U$, so $C \cap \den{\rho} = \den{\rho}$. Definition~\ref{def:lrich-lc} gives an open $V$ with $\den{\rho} \not\subseteq V$ and $Q_w \subseteq V$ for every $w \in \den{\rho}$. Every answer meeting $\den{\rho}$ is $Q_w$ for some such $w$, so by Proposition~\ref{prop:risk}, $\den{\rho} \subseteq V$, a contradiction.

    By Lemma~\ref{lem:lc-nwd}, $C$ is nowhere dense. A countable cover of $\W$ by such sets would make $\W$ meager in itself, which is impossible in a Baire space.
\end{proof}

\begin{proof}[Proof of Example~\ref{ex:three}]
    All three answers are dense, since every cylinder $[\rho]$ contains $\rho 0^{\omega} \in P$, $\rho 1^{\omega} \in M$, and $\rho (01)^{\omega} \in R$. In particular $P \cap [\tau]$ and $M \cap [\tau]$ are non-empty for every $\tau$. Fix enumerations of $P$ and $M$. For a history $\sigma$ with $\den{\sigma} = [\tau]$ non-empty, let $G(\sigma) = \W \setminus \{x\}$, where $x$ is the first element of $M \cap [\tau]$ if $\tau$ is empty or ends in $0$, and the first element of $P \cap [\tau]$ otherwise ($G(\sigma) = \W$ if $\den{\sigma} = \emptyset$). Each $G(\sigma)$ is open, since singletons are closed.

    \emph{Novelty.} Every prediction has $x \in \den{\sigma} \setminus G(\sigma)$.

    \emph{Validity.} $Q_w \subseteq \W \setminus \{x\}$ iff $x \notin Q_w$. So a prediction removing a point of $M$ is valid at $w$ iff $w \notin M$, and one removing a point of $P$ is valid iff $w \notin P$.

    \emph{Convergence.} Fix $w$ and an environment $\varepsilon$ for $w$, and let $\tau_t$ be the longest cylinder token in $\varepsilon|t$, so $\den{\varepsilon|t} = [\tau_t]$ and $\tau_t$ is a prefix of $w$. For each $n$, Lemma~\ref{lem:dil} applied to $[w|n]$ gives a stage after which $[\tau_t] \subseteq [w|n]$, that is, $|\tau_t| \geq n$; so $|\tau_t| \to \infty$. If $w \in P$, all sufficiently long prefixes of $w$ end in $0$, so eventually every prediction removes a point of $M$, which is valid at $w$. If $w \in M$, eventually every prediction removes a point of $P$, which is valid. If $w \in R$, every prediction is valid, since none removes a point of $R$.

    \emph{Unidentifiability.} $R$ contains no cylinder, since $P$ is dense, so every closed subset of $R$ is nowhere dense. If $R$ were $\mathbf{\Sigma}^0_2$, then $\W = R \cup P \cup M$ would be a countable union of nowhere dense closed sets and (as $P \cup M$ is countable) singletons, which are nowhere dense since the Cantor space has no isolated points, contradicting the Baire category theorem. So $R$ is not $\mathbf{\Sigma}^0_2$, and $\Qu$ is not identifiable in the limit by Proposition~\ref{fact:id}. Finally, the Cantor space is a Baire space, so Lemma~\ref{lem:nwd} rules out an $\ell$-rich locally closed cover.
\end{proof}

\begin{proof}[Proof of Theorem~\ref{prop:indep}]
    (i) The four witnesses are Example~\ref{ex:rationals} (identifiable and $\ell$-generable); $\Qu_{\{L_1,L_2\}}$ for two distinct infinite languages, identifiable by Lemma~\ref{lem:finite-id} and not $\ell$-generable by Proposition~\ref{prop:finite-imp}; Example~\ref{ex:three} ($\ell$-generable and not identifiable, proved above); and Example~\ref{ex:parity} (neither). (ii) Every $\ell$-generable binary question is identifiable by Theorem~\ref{prop:binary}, and $\Qu_{\{L_1, L_2\}}$ is a binary question that is identifiable but not $\ell$-generable.
\end{proof}

\end{document}